\documentclass[11pt]{article}

\usepackage[final]{acl}
\usepackage{times}
\usepackage{latexsym}
\usepackage[T1]{fontenc}
\usepackage[utf8]{inputenc}
\usepackage{microtype}
\usepackage{comment}
\usepackage{graphicx}
\usepackage{booktabs}
\usepackage{amsmath}
\usepackage{amssymb}
\usepackage{tikz}
\usetikzlibrary{arrows.meta, calc}

\definecolor{retaingray}{RGB}{136,135,128}
\definecolor{retainfill}{RGB}{241,239,232}
\definecolor{subcoral}{RGB}{216,90,48}
\definecolor{subfill}{RGB}{250,236,231}
\definecolor{deldark}{RGB}{114,31,19}
\definecolor{delfill}{RGB}{245,196,179}

\usepackage{todonotes}

\title{Show, Don't Just Attribute: Grounding Interpretability Scores in Human Edits}

\author{
  \textbf{Kenji Hilasaca}$^{1}$ \quad \textbf{Nouran Khallaf}$^{1,2,3}$ \quad \textbf{Serge Sharoff}$^{1}$ \\
  $^{1}$University of Leeds, UK \quad $^{2}$Lancaster University, UK \quad $^{3}$Alexandria University, Egypt \\
  \texttt{\{pjbd103,s.sharoff\}@leeds.ac.uk}, \texttt{n.a.khallaf@lancaster.ac.uk}
}

\newcommand{\simalign}{SimAlign}

\begin{document}
\maketitle

\begin{abstract}
    Token attribution methods assign importance scores to individual words to explain model predictions, and their heatmaps are increasingly trusted to guide downstream decisions, yet researchers rarely test whether these scores mirror actual human decision-making. In the context of complexity prediction, we introduce a behavioral benchmark using observed-edit plausibility to evaluate whether feature attributions prioritize words that humans naturally simplify over unedited text. Using a large collection of sentence pairs across four languages, we derive binary reference labels from edits observed between human-written Wikipedia and Vikidia versions instead of subjective annotator rationales. We compare Integrated Gradients (IG), SHAP, and Attention-aware LRP (AttnLRP). Evaluated via Average Precision across four languages, SHAP (AP 0.664--0.712) and AttnLRP (AP 0.667--0.737) consistently outperform language-specific edit frequency baselines (the share of edited tokens) by 5.1--9.7 percentage points. Conversely, IG performance depends heavily on baseline choices: a padding baseline performs 3.3--3.5 points below simple edit frequencies, while \texttt{[MASK]} or zero baselines reach only 0.3--2.1 points above them, still 3.4--5.8 points behind SHAP. Part-of-speech diagnostics reveal that SHAP and AttnLRP gain more predictive power than IG on content words and on almost every other word class, whereas IG captures these patterns only weakly. An explanation can thus pass internal sanity checks and still point away from what humans change: grounding evaluation in natural edit behavior provides a behavioral test of whether model explanations deserve that trust.\footnote{Code and data: \url{https://github.com/kenjihilasak/Show-Dont-Just-Attribute}}

\end{abstract}

\section{Introduction}
\label{sec:intro}
Text classification is one of the core NLP tasks.  When applied to detection of which sentences are difficult, classifiers help select training data, control automated rewriting systems, and provide feedback to writers.  Because token-level interpretability methods detect features that contribute most to model predictions, researchers frequently assume these attributions highlight true linguistic difficulty rather than byproducts of the classification architecture.  This unstated assumption presupposes that complexity classifiers learn representations aligned with human-perceived difficulty, allowing their attributions to serve as operational heatmaps for text simplification.  However, this is a stronger claim than licensed by the prediction accuracy: a token can be useful to a model (because this token shifts the prediction score) without being a candidate a human editor would modify to simplify the sentence. Interpretability researchers have repeatedly called for evaluating this gap against external behavioral metrics \citep{jacovi-goldberg-2020-towards,atanasova-etal-2020-diagnostic}. The gap is a question of trust: if an attribution heatmap is used to decide what a system or a writer should rewrite, its users implicitly trust that it points to what humans find difficult, and an unvalidated heatmap can silently redirect edits to the wrong words.

\begin{figure*}[t]
\centering
\begin{tikzpicture}[
    scale=0.55, every node/.style={transform shape},
    token/.style={draw, rounded corners=2pt, minimum height=0.8cm, %
                  align=center, inner sep=2pt},
    retained/.style={token, fill=retainfill, draw=retaingray, text=black},
    substituted/.style={token, fill=subfill, draw=subcoral, text=subcoral},
    deleted/.style={token, fill=delfill, draw=deldark, text=deldark},
    edge/.style={-, line width=0.6pt},
    subedge/.style={edge, draw=subcoral, line width=0.9pt},
    delline/.style={-, dashed, draw=deldark, line width=0.6pt}
]

\node[retained]    (s1)  at (1.10,1)  {Dinosaurs};
\node[retained]    (s2)  at (2.85,1)  {laid};
\node[retained]    (s3)  at (4.00,1)  {eggs};
\node[substituted] (s4)  at (5.15,1)  {some};
\node[retained]    (s5)  at (6.60,1)  {of which};
\node[retained]    (s6)  at (8.45,1)  {have been};
\node[substituted] (s7)  at (10.50,1) {preserved};
\node[deleted]     (s8)  at (12.05,1) {as};
\node[deleted]     (s9)  at (13.60,1) {petrified};
\node[retained]    (s10) at (15.50,1) {fossils};

\node[retained]    (t1) at (3.55,-1)  {Dinosaurs};
\node[substituted] (t2) at (5.30,-1)  {also};
\node[retained]    (t3) at (6.45,-1)  {laid};
\node[retained]    (t4) at (7.60,-1)  {eggs};
\node[retained]    (t5) at (9.05,-1)  {of which};
\node[retained]    (t6) at (10.75,-1) {fossils};
\node[retained]    (t7) at (12.55,-1) {have been};
\node[substituted] (t8) at (14.20,-1) {found};

\draw[edge, retaingray]
    (s1.south) .. controls +(0,-0.7) and +(0,0.7) .. (t1.north)
    (s2.south) .. controls +(0,-0.7) and +(0,0.7) .. (t3.north)
    (s3.south) .. controls +(0,-0.7) and +(0,0.7) .. (t4.north)
    (s5.south) .. controls +(0,-0.7) and +(0,0.7) .. (t5.north)
    (s6.south) .. controls +(0,-0.7) and +(0,0.7) .. (t7.north)
    (s10.south) .. controls +(0,-0.7) and +(0,0.7) .. (t6.north);

\draw[subedge]
    (s4.south) .. controls +(0,-0.7) and +(0,0.7) .. (t2.north)
    (s7.south) .. controls +(0,-0.7) and +(0,0.7) .. (t8.north);

\node[retained, minimum width=0.4cm, minimum height=0.4cm, label=right:{\footnotesize retained}] at (2.5,-2.2) {};
\node[substituted, minimum width=0.4cm, minimum height=0.4cm, label=right:{\footnotesize substituted}] at (6.5,-2.2) {};
\node[deleted, minimum width=0.4cm, minimum height=0.4cm, label=right:{\footnotesize deleted}] at (10.5,-2.2) {};

\end{tikzpicture}
\caption{Automatic word alignment between a Wikipedia source sentence and its Vikidia simplification. }
\label{fig:alignment-example}
\end{figure*}
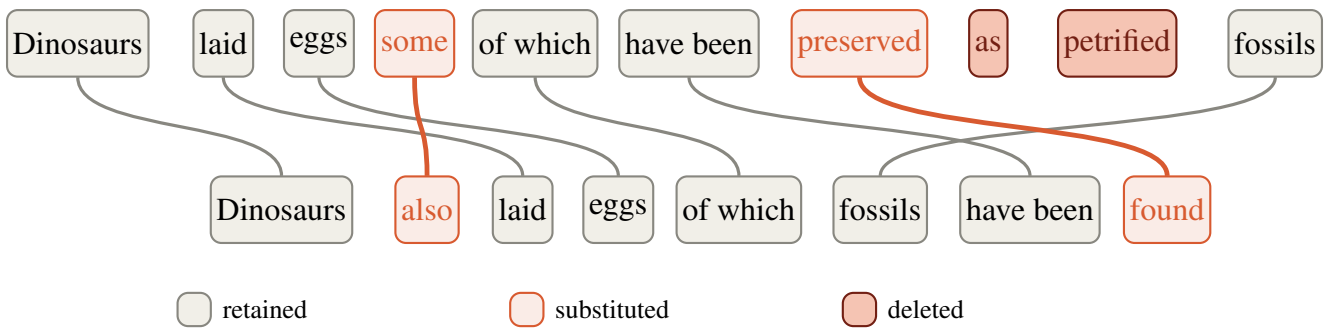

We evaluate this gap using naturally occurring simplifications from Wikipedia and Vikidia\footnote{\url{https://www.vikidia.org/}}, a platform featuring encyclopedia content for ``children and anyone seeking easy-to-read content.'' Unlike Simple English Wikipedia, Vikidia maintains editions across multiple languages under unified editorial guidelines, enabling consistent multilingual evaluation.
A corpus of aligned sentence pairs reflects editorial choices made for human readers, rather than artificial rationales elicited in laboratory settings. Aligning complex Wikipedia sentences with their Vikidia counterparts shows which source tokens human editors deleted, substituted, or expanded. These empirical edit locations provide an objective benchmark to test which interpretability methods align with observed human interventions.
Figure \ref{fig:alignment-example} provides an example of automatic word alignment for a Wikipedia sentence from our corpus with its simplified version in Vikidia.  

We address a core question: \emph{do token attributions from complexity classifiers rank observed human edits above unedited tokens}?  We evaluate multiple sentence-difficulty classifiers across three attribution families: path-based Integrated Gradients (IG) \citep{sundararajan-etal-2017-axiomatic}, perturbation-based SHapley Additive exPlanations (SHAP) \citep{lundberg-lee-2017-unified}, and relevance propagation via Attention-aware LRP (AttnLRP) \citep{achtibat-etal-2024-attnlrp}. To ensure results do not reflect configuration artifacts, we vary the reference baselines for IG and the output targets (probabilities versus logits) for SHAP. Experiments span four major Vikidia languages: English, Spanish, French, and Italian.  Following established rationale-evaluation protocols for continuous scores \citep{deyoung-etal-2020-eraser}, we evaluate rankings using Area Under the Precision-Recall Curve (AUPRC) and report sentence-pair bootstrap confidence intervals. Finally, we use part-of-speech diagnostics to test whether attribution differences reflect a systematic split between lexical content words and structural function words.  

Our contributions are threefold:
\begin{enumerate}\setlength{\itemsep}{0pt}\setlength{\parskip}{0pt}
    \item We formulate \textbf{observed-edit plausibility}, an evaluation protocol that tests whether token attributions prioritize naturally occurring human edits, grounding interpretability in behavioral evidence without assuming those edits constitute exhaustive rationales.
    \item We release \textbf{a multilingual benchmark}, comprising 9,584 word-aligned Wikipedia--Vikidia sentence pairs across four languages with explicit source-token edit labels for evaluating complexity attribution.
    \item We empirically demonstrate \textbf{differences in attribution methods}, showing through sentence-pair bootstrap AUPRC that attribution methods reach opposing plausibility conclusions on identical data: SHAP ranks observed edits above chance for every classifier tested, and AttnLRP for three of the four, whereas Integrated Gradients often performs near or below chance depending on its reference baseline.
\end{enumerate}

\section{Related Work}
\label{sec:related}

\paragraph{Human simplification as behavioral evidence.}
Text simplification may involve deletion, substitution, restructuring, and explanation \citep{siddharthan2014survey,alva-manchego-etal-2020-data}. Existing datasets often provide controlled rewrites or evaluation references \citep{xu-etal-2016-optimizing,alva-manchego-etal-2020-asset}. More recent work also annotates simplification strategies and investigates classifier explanations for Easy-to-Read text \citep{khallaf-etal-2025-reading}. We use naturally occurring Wikipedia--Vikidia rewrites for a different purpose: not to train a simplifier, but to construct an external location-based target for explanation evaluation. This setting is multilingual and open, but it is also observational; edit locations must not be equated with exhaustive human rationales.

\paragraph{Interpretable complexity prediction and class-level explanations.}
Prior work has argued that text simplification pipelines should include transparent preliminary stages, especially predicting whether a text needs simplification and identifying which parts are complex \citep{garbacea-etal-2021-explainable}. In a broader text-classification setting, \citet{ronnqvist-etal-2022-explaining} use IG-based saliency with repeated training and explanation runs to derive stable class-level keyword explanations, showing that individual prediction-level attributions can be noisy. Our work is complementary: we do not aggregate explanations into class descriptors or use them directly to guide a simplification system. Instead, we evaluate whether sentence-level token rankings correspond to source-word locations where human editors actually intervened.

\paragraph{Plausibility and faithfulness of NLP explanations.}
Attributions can look linguistically plausible while failing to support a human-centred interpretation \citep{atanasova-etal-2020-diagnostic,jacovi-goldberg-2020-towards}. ERASER distinguishes agreement with human rationales from causal faithfulness to a model, and evaluates continuous token scores with AUPRC \citep{deyoung-etal-2020-eraser}. We adapt only the former perspective. Our labels are observed edits rather than elicited rationales, so we do not claim to measure human-rationale agreement or causal faithfulness. Instead, we measure whether attribution scores rank observed edit locations highly. This is a deliberately narrower construct, which we call \emph{observed-edit plausibility}. It complements work that uses IG to guide readability-controlled simplification \citep{hayakawa-etal-2025-uol}: rather than assuming that influential spans are suitable edit targets, we test their correspondence with natural edits. Comparing IG with SHAP and AttnLRP also lets us ask whether the observed-edit signal is method-specific rather than an inevitable property of the classifier.

\section{Data and Observed Edit Targets}
\label{sec:data}

Our corpus contains comparable Wikipedia--Vikidia sentence pairs in four languages: English, Spanish, French, and Italian. Text-complexity labels can be inherently noisy; therefore, estimating the classifier's uncertainty is crucial to ensure we evaluate token attributions only on predictions the model makes with high stability and confidence. To achieve this, we apply a Monte Carlo (MC) Dropout uncertainty filter \citep{gal-ghahramani-2016-dropout}. Specifically, we quantify uncertainty using Sampled Max Probability (SMP) \citep{shelmanov-etal-2021-certain}, which estimates predictive uncertainty by averaging class probabilities over $T$ stochastic forward passes with dropout enabled at inference time. 

We apply a strict composite filter to the corpus: we retain a pair only when the model predicts the Wikipedia sentence as complex \emph{and} the Vikidia sentence as simple, while also assigning low epistemic uncertainty ($\mathrm{SMP} \le 0.1$) to both predictions. Before this filter, treating the corpus source as a weak label (Wikipedia = complex, Vikidia = simple), the classifier achieves .646 sentence-level accuracy and .626 macro F1 over the 102,923 four-language source pairs. While the model does confidently misclassify some sentences (e.g., assigning low SMP to a Vikidia sentence incorrectly predicted as complex), our directional constraint explicitly discards them. This combined filtering yields 17,083 high-confidence pairs, an overall retention rate of 16.6\%. Table~\ref{tab:corpus-multilingual} breaks this down by step: the largest reduction comes from the class-contrast requirement (33.2\% retained), which is needed so that each explained prediction is complex and has a simple counterpart; the uncertainty filter then keeps half of these pairs (50.0\%), and the one-to-one requirement for word alignment, together with full attribution coverage, keeps 56.0\% of the rest, so that 9.3\% of the source pairs are evaluated. On this retained subset, weak-label agreement is perfect by construction. We therefore use the filter strictly to isolate clear, reliable model-contrast cases for attribution analysis, not as an independent proof of classifier correctness, semantic equivalence, or gold human complexity annotation.

Token-level evaluation begins with 9,584 one-to-one pairs (9,571 after coverage exclusions; Section~\ref{subsec:results-diagnostics}). The French subset is substantially larger than the others, which necessitates macro-averaging along with separate reporting for each language.

\begin{table}[t]
\centering
\small
\resizebox{\columnwidth}{!}{%
\begin{tabular}{lrrrrr}
\toprule
Lang. & Source & Contrast & SMP & Eval. & \% \\
\midrule
\textit{en} & 3,889 & 1,341 & 614 & 362 & 9.31\% \\
\textit{es} & 6,006 & 1,710 & 747 & 455 & 7.58\% \\
\textit{fr} & 84,972 & 28,946 & 14,882 & 8,272 & 9.73\% \\
\textit{it} & 8,056 & 2,166 & 840 & 482 & 5.98\% \\
\midrule
Total & 102,923 & 34,163 & 17,083 & 9,571 & 9.30\% \\
\bottomrule
\end{tabular}
}
\caption{Pairs retained at each filtering step. \emph{Contrast}: the Wikipedia sentence is predicted complex and the Vikidia sentence simple. \emph{SMP}: both predictions also have $\mathrm{SMP} \le 0.1$. \emph{Eval.}: one-to-one sentence alignments, which provide the source-token observed edit targets, in which every method scores every evaluable token (the common universe of Table~\ref{tab:edit-auprc}). \emph{\%}: evaluated pairs as a share of source pairs.}
\label{tab:corpus-multilingual}
\end{table}

\subsection{Word Alignment and Edit Labels}
\label{subsec:labels}

We process both sides with language-specific spaCy pipelines \citep{honnibal2020spacy} to obtain token boundaries, lemmas, and POS tags. Token boundaries support the character-overlap aggregation of attribution scores into word tokens, lemmas help distinguish lexical substitutions from inflection-only changes, and POS tags support the grammatical diagnostics in Section~\ref{subsec:discussion-interpretation}. We then align pairs with \simalign{} \citep{sabet-etal-2020-simalign}, an unsupervised word aligner that requires no parallel training data: it embeds the tokens of both sentences with a multilingual encoder (here XLM-RoBERTa-large), builds a cosine-similarity matrix between source and target tokens, and extracts links from it. We use its IterMax heuristic, which iteratively adds mutual-argmax links among still-unaligned tokens, improving recall over a single mutual-argmax pass. For each Wikipedia token $i$, we define a binary observed-edit label $h_i$. It is positive when the token is deleted, substituted with a different lemma, or expanded into multiple Vikidia tokens; it is negative when the token is retained. 

Throughout, an \emph{edit} denotes an observed difference between aligned Wikipedia and Vikidia sentences. This definition deliberately distinguishes an edit location from a universal complexity label. It captures where editors visibly intervene, while excluding grammatical changes that preserve the lexical item. Alignment errors and unobserved sentence-level rewrites remain possible. A manual inspection of 40 English and Spanish pairs found 30 to be acceptable simplifications, in which the edited tokens reflect strategies such as omission, lexical substitution, and compression. For example, ``This was a situation unlike that in most other contemporary societies, which were either tribal or kingdoms ruling over relatively large territories'' becomes ``This was different from other societies, which were tribal, or kingdoms ruling over relatively large territories'' (compression and omission). The remaining pairs are near-copies or differ in content rather than simplify. 

\section{Methodology: Observed-Edit Plausibility}
\label{sec:method}

\subsection{Classifier and Attribution Scores}
\label{subsec:attributions}

We evaluate interpretability mechanisms using the noise-robust sentence-complexity classifiers of \citet{khallaf-sharoff-2026-much}.  In spite of the rise in popularity of far larger generative LLMs such as ChatGPT or LLaMA, they do not consistently outperform smaller PLMs such as BERT on text classification tasks \cite{edwards24incontext,khallaf-sharoff-2026-much}. Therefore, we do not include LLM-based classifiers due to their high computational costs and marginal benefits for this task.

These binary classifiers are trained to predict whether a sentence is too complex and needs to be simplified. For each Wikipedia source sentence (drawn from Wikipedia and predicted complex by the classifier; Section~\ref{sec:data}), we compute signed token-score rankings with three attribution families. IG is computed over the model's input embeddings, targeting the complex-class logit with 50 trapezoidally weighted integration steps. Our primary IG baseline is the padding-token embedding (IG--PAD); as sensitivity variants we replace every non-special word embedding with the \texttt{[MASK]} embedding (IG--MASK) or with a zero vector (IG--zero), keeping special tokens and position embeddings, integrated with 1,000 steps. SHAP is computed with Partition SHAP \citep{lundberg-lee-2017-unified}, which estimates Shapley values over a hierarchical clustering of text segments, masking absent segments. Our primary SHAP configuration explains the complex-class probability (SHAP--prob); the variant SHAP--logit uses the same masker and partition but explains the raw complex-class logit, matching the IG target. AttnLRP \citep{achtibat-etal-2024-attnlrp} extends layer-wise relevance propagation \citep{bach-etal-2015-pixel} to attention and normalization layers: it redistributes the complex-class logit backwards through the network with one forward and one backward pass, and requires no baseline. Implementation details are given in Appendix~\ref{app:classifier-config}. SHAP is substantially more expensive than the other methods: across the four languages, the attribution loop took about 4.15 summed GPU-hours for SHAP versus 5.6 minutes for IG--PAD on a single NVIDIA L40S GPU (Appendix~\ref{app:runtime}).

For all methods, evaluation is performed in the same spaCy token space used for the observed-edit labels. The attribution units are first mapped back to character spans in the original Wikipedia sentence: IG assigns scores to the subword units used internally by each classifier's BERT tokenizer, while SHAP assigns scores to the text segments defined by its partition, and AttnLRP to subwords. We then assign each evaluable spaCy token the signed sum of all subword or segment scores whose character spans overlap that token. Special model tokens are retained during attribution computation when required, but are excluded from evaluation; punctuation and whitespace spaCy tokens are also excluded. A pair enters the comparison only if its source is not truncated and every evaluable spaCy token receives a score from every method. This conservative common-universe rule prevents AP differences from reflecting different evaluated token sets. Let $a_i^{(m)}$ be the resulting signed score for source token $i$ under method $m$; larger values are ranked earlier.

Before word-level aggregation and token exclusions, we check the IG completeness residual for each sentence, $\left|\sum_t\mathrm{IG}_t-[f(x)-f(x')]\right|$, where $x'$ is the padded baseline. We pre-specify acceptance thresholds of at most 1\% median relative error and 5\% relative error at the 95th percentile within each language.

\subsection{Primary Metric: Edit-Label AUPRC}
\label{subsec:auprc}

For each language $\ell$ and attribution method $m$, we pool evaluable source tokens from the common evaluated one-to-one pairs. Each token has a binary observed-edit label $h_i$ and a signed attribution score $a_i^{(m)}$. Since the score magnitudes are on different scales across methods, we evaluate within-method ranking: tokens with larger signed scores are treated as earlier predictions of observed edit targets.

At every attribution threshold $\tau$, let $S_\tau^{(m)}=\{i:a_i^{(m)}\geq\tau\}$ be the set of tokens selected by method $m$ at that threshold. We calculate
\[
\begin{aligned}
\mathrm{Precision}^{(m)}(\tau)&=\frac{\sum_{i\in S_\tau^{(m)}}h_i}{|S_\tau^{(m)}|},\\
\mathrm{Recall}^{(m)}(\tau)&=\frac{\sum_{i\in S_\tau^{(m)}}h_i}{\sum_i h_i}.
\end{aligned}
\]
We compute the step-wise area under this precision--recall curve as Average Precision (AP), denoted $\mathrm{AUPRC}_{\mathrm{edit}}$. This is our primary observed-edit plausibility measure: it is high when observed edit targets appear early in the score-ranked token list, and low when high-scored tokens are mostly retained or otherwise unedited. AP therefore evaluates whether a method prioritizes human edit locations without imposing a single arbitrary attribution threshold.

In the sentence in Figure~\ref{fig:alignment-example}, the top SHAP scores are assigned to edited tokens, e.g., ``petrified'' ($h_i=1$, $a_i=0.112$), ``as'' ($h_i=1$, $a_i=0.005$), and ``preserved'' ($h_i=1$, $a_i=0.004$). By contrast, the top IG scores include retained tokens, e.g., ``laid'' ($h_i=0$, $a_i=0.087$), ``eggs'' ($h_i=0$, $a_i=0.020$), and ``which'' ($h_i=0$, $a_i=0.005$). 

The language-specific edit prevalence, $\sum_i h_i / N$ (the share of edited tokens, i.e., the edit-frequency baseline), is the horizontal no-skill precision reference for the PR curve. It is the expected precision of a random token ranking.
We report this prevalence beside every AP value as an interpretable descriptive comparison, not as a separate hypothesis test. We report scores separately for each language and use an unweighted macro-average only as a descriptive cross-lingual summary.

\subsection{Uncertainty, Diagnostics, and Scope}
\label{subsec:diagnostics}

For the primary metric, we estimate 95\% percentile confidence intervals from 1,000 bootstrap resamples of sentence pairs within each language (seed 42). All methods are scored on the same resamples, which also yields paired intervals for AP differences between methods. We do not add POS, dependency, or operating-point diagnostics to the primary claim; the reported result is the edit-label ranking evaluation.

\section{Results}
\label{sec:results}

\begin{figure*}[!t]
\centering
\includegraphics[width=\textwidth]{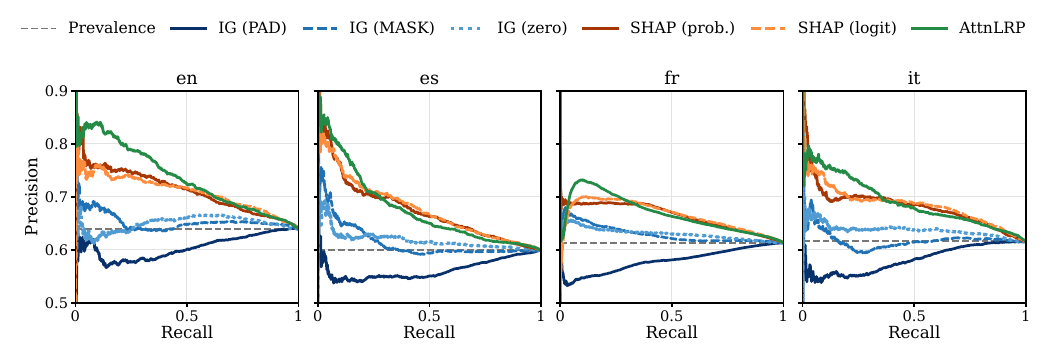}
\caption{Precision--recall curves for ranking observed edit targets on the common token universe. Dashed grey lines mark the language-specific edit-prevalence reference. Blue shades show IG with PAD, MASK, and zero baselines; orange shades show SHAP explaining the probability or the logit; green shows AttnLRP.}
\label{fig:pr-curves}
\end{figure*}

\subsection{Do Attributions Prioritize Observed Edits?}
\label{subsec:results-auprc}

The main result is in Figure~\ref{fig:pr-curves}. In every language, both SHAP curves and the AttnLRP curve lie above the edit-prevalence reference across most of the recall range, so their highest-scored tokens contain observed edit targets at a higher-than-chance rate. IG--PAD lies predominantly \emph{below} that reference, while IG--MASK and IG--zero hover just above it. The same classifier and the same observed-edit labels therefore yield \emph{opposite} plausibility conclusions depending on the attribution method and, for IG, on its baseline.

\begin{table*}[t]
\centering
\small
\resizebox{\textwidth}{!}{%
\begin{tabular}{llccccccccc}
\toprule
 & & & \multicolumn{3}{c}{IG} & \multicolumn{2}{c}{SHAP} & & \multicolumn{2}{c}{Difference vs.\ best IG [paired 95\% CI]} \\
\cmidrule(lr){4-6}\cmidrule(lr){7-8}\cmidrule(lr){10-11}
Classifier & Eval. set & Prev. & PAD & MASK & zero & prob & logit & AttnLRP & SHAP--prob & AttnLRP \\
\midrule
\multicolumn{11}{l}{\textit{A. Primary classifier (Sentence-BERT/GMM), language-level evaluation}} \\
 & en & .640 & .605 & .654 & .650 & .712 & .710 & \textbf{.737} & +5.8 [4.3, 7.4] & +8.3 [6.7, 10.0] \\
 & es & .599 & .564 & .615 & .618 & .675 & \textbf{.677} & .676 & +5.7 [4.1, 7.2] & +5.7 [4.3, 7.2] \\
 & fr & .613 & .580 & .629 & .630 & .664 & .665 & \textbf{.667} & +3.4 [3.0, 3.7] & +3.7 [3.4, 4.0] \\
 & it & .616 & .582 & .619 & .637 & .683 & .686 & \textbf{.690} & +4.6 [3.1, 5.9] & +5.3 [3.8, 6.6] \\
 & Macro & .617 & .583 & .629 & .634 & .683 & .684 & \textbf{.692} & +4.9 & +5.7 \\
\midrule
\multicolumn{11}{l}{\textit{B. Robustness check, held-out-language macro evaluation}} \\
French GMM SBERT & en/es/it & .618 & .584 & .629 & .635 & .690 & .691 & \textbf{.701} & +5.4 & +6.4 \\
English CT/NTM GMM SBERT & es/fr/it & .609 & .606 & .636 & .654 & .669 & .678 & \textbf{.703} & +1.5 & +5.0 \\
English LS GMM SBERT & es/fr/it & .609 & .605 & .600 & .606 & \textbf{.654} & .641 & .584 & +4.8 & $-$2.2 \\
French LS GMM BERT & en/es/it & .618 & .620 & .657 & .630 & .689 & .690 & \textbf{.695} & +3.2 & +3.8 \\
\bottomrule
\end{tabular}
}
\caption{Observed-edit AP/AUPRC on the common token universe (9,571 pairs). Block A reports per-language results for the primary classifier and all attribution configurations; the best AP per row is in bold. The last two columns give the AP difference, in points, between SHAP--prob or AttnLRP and the better of IG--MASK and IG--zero in that language (``best IG''), with a paired sentence-pair bootstrap interval; macro rows report the mean difference. Block B reports held-out-language macro results, excluding each classifier's training language; the first row is the primary classifier. Per-method bootstrap intervals are given in Appendix~\ref{app:bootstrap}.}
\label{tab:edit-auprc}
\end{table*}

Three results hold for the primary classifier. First, the advantage of SHAP is not an artifact of its output scale: SHAP--logit and SHAP--prob differ by at most 0.3 AP points in any language, with paired intervals that include zero, although their token rankings are not identical (median within-sentence Spearman .80--.82). Second, IG is highly sensitive to its baseline: replacing PAD with MASK or zero raises AP by 3.7--5.5 points, moving IG from below to slightly above prevalence, yet SHAP still exceeds the best IG baseline in every language by 3.4--5.8 points, with paired intervals that exclude zero. Third, AttnLRP, a third family with no baseline, matches or exceeds SHAP--prob in every language (by 0.1--2.5 points) and exceeds the best IG baseline by 3.7--8.3 points; it is also the cheapest method (1.9 minutes for all four languages, Appendix~\ref{app:runtime}), making it both the cheapest and the most plausible configuration for this classifier. The held-out classifier block shows that the SHAP--IG--PAD gap is not an artifact of a single checkpoint: across the additional classifiers, SHAP remains higher by 4.9--10.6 points, even though IG--PAD is not below prevalence for every classifier. AttnLRP is less stable across checkpoints: for English LS GMM SBERT it falls below prevalence (macro .584 vs.\ .609) and below the best IG baseline.

Because sentence pairs are aligned automatically, part of the edit signal may come from loosely related pairs. The corpus was aligned with SentAlign further restricting the language-specific similarity thresholds of \citet{hilasaca-sanchez-etal-2026-align} to reduce noise in the evaluation set, setting BGE $\ge 0.80$ for English; LaBSE $\ge 0.70$ for the other languages (with the upper bound of $0.95$). This lowers prevalence by 3.7--8.8 points (e.g., French .613$\rightarrow$.525) but preserves the ranking: SHAP and AttnLRP exceed the best IG baseline by 3.9--10.0 AP points in every language, with document-bootstrap intervals above zero (Appendix~\ref{app:similarity}).

\begin{figure*}[t]
\centering
\includegraphics[width=\textwidth]{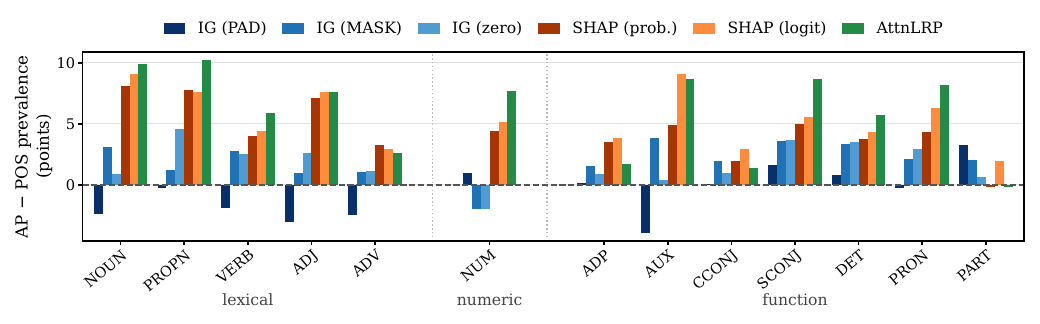}
\caption{POS-conditioned AP lift for observed-edit plausibility, in AP points. Bars show AP within each POS tag minus the edit prevalence within that same POS tag, averaged without language weighting over languages where the POS-specific AP is defined. Colours as in Figure~\ref{fig:pr-curves}: blue shades for IG baselines, orange shades for SHAP outputs, green for AttnLRP.}
\label{fig:pos-ap-lift}
\end{figure*}

The AP gap is not merely an artifact of POS distribution. Figure~\ref{fig:pos-ap-lift} provides a POS-conditioned diagnostic of the same ranking behavior. For each language, POS tag, and attribution method, we recompute AP using only tokens with that POS tag, then subtract the edit prevalence within the same POS group. A positive value therefore means that the method ranks observed edit targets above the POS-specific prevalence reference, rather than merely benefiting from a POS category that is often edited. The plotted values are unweighted averages of these language-level lifts, so the much larger French subset does not dominate the diagnostic. SHAP shows substantial positive lift across core lexical categories, including \textsc{noun} ($+8.1$ points), \textsc{adj} ($+7.1$), and \textsc{verb} ($+4.0$), and SHAP--logit and AttnLRP follow the same pattern (\textsc{noun} $+9.1$ and $+9.9$). IG--PAD is below the POS-specific prevalence baseline for the same categories, including \textsc{noun} ($-2.4$), \textsc{adj} ($-3.0$), and \textsc{verb} ($-1.9$); IG--MASK and IG--zero are mostly positive but small (at most $+4.6$). Sparse or opaque POS categories (\textsc{intj}, \textsc{sym}, \textsc{x}, and internally grouped \textsc{other}) are omitted from the plot but retained in the released CSVs.

\subsection{Attribution Diagnostics and Coverage}
\label{subsec:results-diagnostics}
All IG variants pass the pre-specified completeness criteria in every language (IG--PAD with 50 steps, MASK and zero with 1,000). SHAP--logit reproduces the SHAP--prob text segments and satisfies the Shapley efficiency property. AttnLRP relevance does not conserve the logit in our implementation (median relative residual 1.03--1.14), so we use it only as a ranking. Thirteen pairs (0.136\%) are excluded because an evaluable spaCy token could not be matched to a model subword; Appendix~\ref{app:diagnostics} gives full diagnostics.

\section{Discussion}
\label{sec:discussion}

\subsection{Interpreting Observed-Edit Plausibility}
\label{subsec:discussion-interpretation}

The result is not a simple human--machine attribution mismatch; it is a method- and configuration-sensitive mismatch. Two very different families, perturbation-based SHAP and relevance-propagating AttnLRP, rank observed edit targets above non-edited tokens in all four languages, and SHAP does so whether it explains the probability or the logit. Path-gradient IG does not: its plausibility depends on the baseline, and even its best baseline remains clearly below SHAP. This does not show that SHAP or AttnLRP is causally faithful, nor that every unedited token is easy. It shows that observed-edit plausibility is a useful external test: some attribution configurations pass it, and others do not.

\begin{figure}[t]
\centering
\includegraphics[width=0.95\columnwidth]{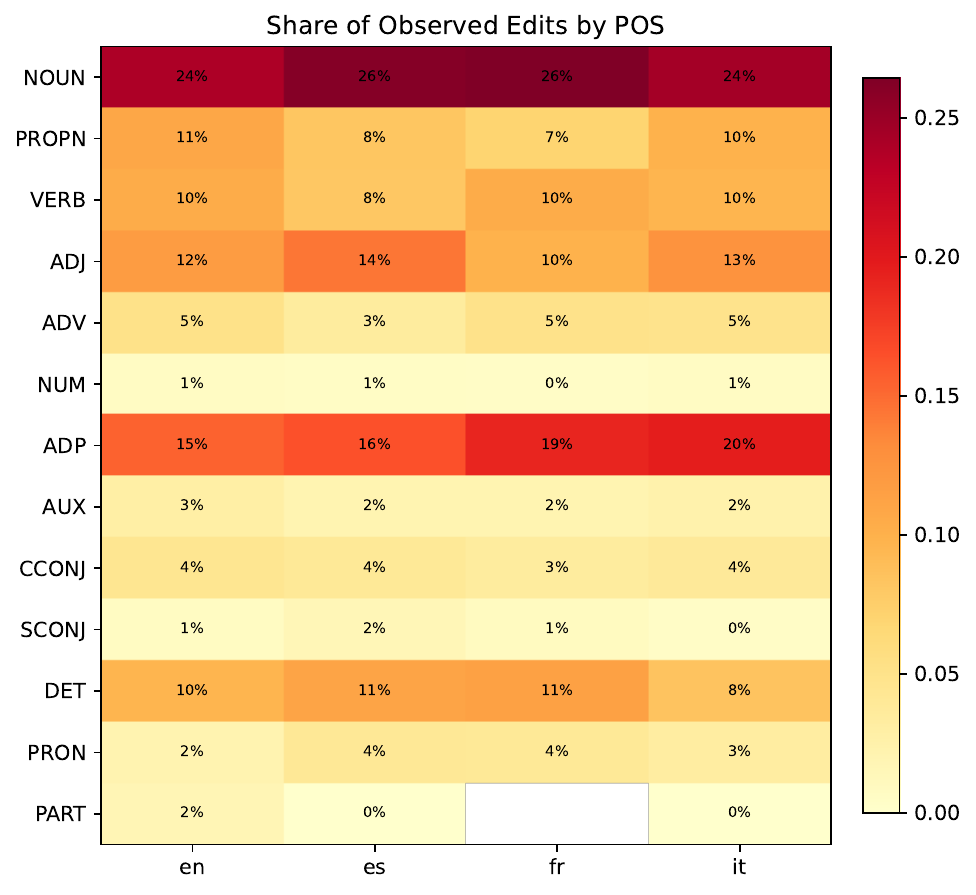}
\caption{Distribution of observed edit targets by POS and language. Each column is normalized by the total number of observed edit targets in that language; cells show the share of positives contributed by each POS category. Sparse or opaque POS categories are omitted.}
\label{fig:pos-edit-share}
\end{figure}

Figure~\ref{fig:pos-edit-share} shows that the observed edits themselves are strongly POS-structured. On the common token universe, lexical categories account for 60.6\% of observed edit targets, compared with 38.7\% for function-word categories and 0.6\% for numerals. Nouns are the largest single source of observed edits in every language (23.9--26.4\% of positives), while adpositions, determiners, adjectives, and verbs also contribute substantial shares. The high absolute counts for adpositions and determiners mainly reflect their frequency in the corpus; within POS categories, common lexical classes such as adverbs, verbs, adjectives, and nouns have higher edit prevalence than determiners, auxiliaries, or numerals. This distribution explains why the diagnostic in Section~\ref{subsec:results-auprc} (Figure~\ref{fig:pos-ap-lift}) is conditioned on POS: a plausible edit-target ranking should not simply prefer lexical categories globally, but should also identify the edited tokens within those categories.

Appendix~\ref{app:diagnostics} shows that, relative to SHAP--prob, IG--PAD ranks function words such as determiners, pronouns, and auxiliaries higher and lexical categories lower; since IG--MASK and IG--zero do not show the negative lexical lifts of IG--PAD (Figure~\ref{fig:pos-ap-lift}), this preference is largely a property of the PAD baseline.

\subsection{Why Might IG and SHAP Diverge?}
\label{subsec:discussion-shortcuts}

The baseline experiments point to a concrete cause. IG attributes the difference $f(x)-f(x')$ between the input and the baseline, so the baseline must be a meaningful ``absence'' of evidence. The PAD baseline is not: the classifier assigns the all-padding input a median complex-class probability of .9998, and its logit exceeds that of the actual sentence in 99.8\% of pairs. IG--PAD therefore explains why a sentence is \emph{less} complex than an empty padded input, and its rankings favour tokens that make the input look like well-formed text, such as determiners and auxiliaries. The MASK and zero baselines are less extreme (their logit exceeds the input's in 69\% and 21\% of pairs) and give more plausible rankings, but they still remain below SHAP. The token rankings of IG also change substantially across baselines (median within-sentence Spearman .33 between PAD and MASK and .06 between PAD and zero). Passing the IG completeness check confirms that the numerical decomposition is faithful to the configured path and baseline; it does not guarantee human-centred plausibility.

SHAP estimates marginal contributions of text segments under coalitions of present and masked context, averaging over many partial inputs rather than one path from one reference. In this setting, that perturbation perspective appears more robust: tokens whose presence changes the complex-class output are also more likely to be tokens that editors delete, substitute, or expand, and this holds for both output scales. AttnLRP reaches the same conclusion without any reference input. We treat this as evidence for robustness under the observed-edit protocol, not as proof that either method recovers human rationales; SHAP still depends on its masker and segmentation, which we do not vary.

SHAP is not uniformly superior for every POS category (particles are too sparse to judge), but under this protocol SHAP and AttnLRP match human edit locations substantially better than IG under any tested baseline.

\subsection{Implications for Simplification Systems and Evaluation}
\label{subsec:discussion-implications}

Systems that use complexity attributions to select or prompt lexical edits should validate that selection against an external editing signal instead of assuming that sentence-level predictive utility transfers to edit-level usefulness. The practical recommendation is therefore not simply to abandon attribution-based guidance, but to avoid treating any single heatmap as self-validating. More broadly, naturally occurring edits offer a scalable complement to elicited rationales for testing human-centred interpretations of NLP explanations, while preserving the distinction between plausibility and causal faithfulness.

\section{Conclusion}
\label{sec:conclusion}

Across the four languages, observed-edit plausibility differentiates attribution methods on a unified edit-labeled corpus.  For the primary classifier, SHAP and AttnLRP rank observed edits above language-specific prevalence references, with SHAP maintaining its advantage regardless of whether it explains output probabilities or raw logits. Conversely, Integrated Gradients (IG) falls below the edit-prevalence reference when using the standard PAD baseline, and recovers only slightly above it when using \texttt{[MASK]} or zero baselines, despite satisfying numerical completeness checks.  Held-out model evaluations confirm that SHAP outperforms IG-PAD for every tested sentence-complexity classifier, whereas AttnLRP falls below prevalence for one of them.  Crucially, our findings strictly evaluate observed-edit plausibility rather than model accuracy or causal faithfulness.  This distinction is essential before any practical deployment of token attributions as simplification guidance: an attribution method should earn trust through behavioral validation, not through internal consistency checks alone.

\section{Limitations}

Observed-edit labels are induced from automatic word links and therefore inherit alignment errors and cannot capture every semantic or discourse-motivated rewrite. The analysis is restricted to high-confidence, one-to-one sentence pairs, four languages, and a small family of recently released sentence-difficulty classifiers; it does not establish whether other model architectures behave similarly. We do not run an exhaustive attribution-method sweep: we vary the IG baseline (PAD, MASK, zero) and the SHAP output (probability, logit), but not IG integration paths or layer-wise variants, SHAP maskers, segmentations or coalition structures, or syntax-aware maskers. AttnLRP relevance does not conserve the target logit in our implementation, so we interpret it only as a ranking. The robustness checks reuse the fixed corpus selected by the original uncertainty-filtering stage rather than re-filtering pairs with each classifier, so they test attribution robustness on a common edit-label universe rather than end-to-end corpus-selection robustness.

Future work should also test syntax-aware attribution and masking strategies, such as SyntaxSHAP \citep{amara-etal-2024-syntaxshap}. This is especially relevant because our POS diagnostics suggest that attribution behavior is strongly mediated by grammatical structure, but our current SHAP configuration does not constrain coalitions by dependency syntax.

\section{Broader Impact}
Token attributions are increasingly used not only to inspect models but to act on them, for example to select the words a simplification system should rewrite, or to give the authors feedback on difficult passages. Our results show that an attribution configuration can pass internal sanity checks, such as IG completeness, and still rank the words human editors actually change below chance. Relying on heatmaps which lack human validation risks misplaced trust, since downstream tools may rewrite the wrong content or leave genuinely difficult content untouched, and the cost falls on the readers simplification is meant to serve, such as children, language learners, and people with cognitive disabilities. Observed-edit plausibility offers an inexpensive behavioral safeguard that practitioners can run before relying on an attribution method.

Our benchmark has a deliberately narrow scope. It covers Wikipedia--Vikidia encyclopedic text in four European languages, its labels describe where editors intervened rather than what an individual reader finds difficult, and high plausibility does not imply causal faithfulness to the model. It should complement, not replace, user studies and faithfulness tests, particularly for other genres, languages, and reader populations.

\section{Ethics Statement}
This study complies with standard NLP ethical guidelines. We use publicly available data from Wikipedia and Vikidia under Creative Commons (CC BY-SA) licenses. Because the source material is encyclopedic, the dataset contains no personally identifiable information (PII) or sensitive personal data. The aim is to foster development of accessibility tools for children, language learners, and individuals with cognitive disabilities. To minimize environmental impact, we focus on BERT-like pretrained language models rather than larger, more computationally expensive architectures, which have been shown to offer no performance advantage in text classification tasks. We do not expect any risks arising from deployment of this study.

AI assistance (Gemini) has been used to improve linguistic infelicities.

\bibliography{custom}

\appendix

\section{Corpus, Alignment, and Edit Labels}
\label{app:data-labels}

This appendix documents the construction of the observed-edit target used in the main evaluation. We start from high-confidence Wikipedia--Vikidia sentence pairs selected by the uncertainty-filtering stage, retain one-to-one sentence alignments, tokenize both sides with language-specific spaCy pipelines, and align source and simplified tokens with \simalign{}. A Wikipedia source token is labeled as an observed edit target when the alignment-induced event marks it as deleted, substituted, or expanded. Tokens that are retained or change only inflectionally are treated as negative examples. Punctuation, whitespace, and special tokens are excluded from the evaluable token universe.

The label is intentionally behavioral and local: it indicates that an editor visibly intervened at that source-token location, not that the token is an exhaustive human rationale or the only possible source of difficulty. The common token universe used in Table~\ref{tab:edit-auprc} and Figure~\ref{fig:pr-curves} is defined in Section~\ref{subsec:attributions}.

\section{Classifier, Tokenizer, and Attribution Configuration}
\label{app:classifier-config}

The primary analysis uses the multilingual Sentence-BERT-based sentence-complexity classifier \path{hannah-khallaf/fr-Sent-GMM-sbert-latest}. Robustness checks additionally evaluate \path{hannah-khallaf/english-sent-intersection-ct-ntm-gmm-12-1}, \path{hannah-khallaf/en-sent-ls-gmm-sbert-4-12}, and \path{hannah-khallaf/fr-sent-ls-gmm-bert-30-11}. For held-out macro summaries, English is excluded for English-trained classifiers and French is excluded for French-trained classifiers.

The classifiers were trained by \citet{khallaf-sharoff-2026-much}; we summarize their reported setup. They fine-tune multilingual BERT-base on the English or French Vikidia--Wikipedia training data for up to ten epochs with early stopping, using the same hyperparameters for the baseline and for each denoising variant. GMM-based denoising uses nine mixture components fitted on either SBERT sentence embeddings with full covariance (\emph{SBERT} models) or BERT \texttt{[CLS]} embeddings with tied covariance (\emph{BERT} models), with the noise threshold set at the dip of a kernel density estimate over GMM noise scores. Label smoothing (\emph{LS}) uses $\epsilon=0.1$; co-teaching (\emph{CT}) increases the forget rate linearly from 0.0 to 0.3 across epochs; \emph{NTM} denotes a noise transition matrix. As reported by \citet{khallaf-etal-2026-predict}, fine-tuning uses AdamW with a learning rate of $5\times10^{-5}$, a cosine decay schedule with 10\% linear warmup, early stopping with patience 5, dropout $p=0.3$, FP16 mixed precision, and gradient clipping; SMP is computed from $T=20$ MC Dropout forward passes.

IG is implemented directly with PyTorch autograd over the Hugging Face model's input embeddings. We attribute the complex-class logit, use the padding-token embedding as the baseline, preserve special tokens during attribution, apply 50 trapezoidally weighted integration steps, and aggregate subword attributions to spaCy tokens by character-offset overlap. The IG--MASK and IG--zero variants keep the attention mask, special tokens, and position and token-type embeddings, and replace the word embedding at every non-special position with the \texttt{[MASK]} embedding or a zero vector; they use the same straight-line path and trapezoidal rule with 1,000 integration points. For SHAP--prob, we use the text \texttt{PartitionExplainer} returned by \texttt{shap.Explainer} for a Hugging Face text-classification pipeline, targeting the complex-class probability. For SHAP--logit, we pass \texttt{shap.Explainer} a function returning the raw classifier logits together with \texttt{shap.maskers.Text(tokenizer)}, the masker SHAP infers for the pipeline, so the masking and partition are unchanged; we verified that both runs produce identical text segments. AttnLRP uses the LXT implementation of the AttnLRP backward rules for BERT, targets the complex-class logit, and computes relevance as input embedding times the modified gradient, summed over embedding dimensions; we verified that the patched model's forward logits match the original (maximum difference $<10^{-6}$). In all methods, larger signed token scores are ranked earlier, and negative scores are retained rather than filtered.

\subsection{Integration Steps and Runtime}
\label{app:runtime}

IG--PAD and IG--MASK pass the completeness criteria at 50 steps; IG--zero requires a denser grid and is reported at 1,000 steps (IG--MASK is also reported at 1,000 for precision). Runtime scales linearly with the number of steps. Table~\ref{tab:runtime} reports the attribution-loop time for the primary classifier, summed over the four languages, on a single NVIDIA L40S GPU.

\begin{table}[h]
\centering
\small
\begin{tabular}{lrr}
\toprule
Method & Steps & Time \\
\midrule
AttnLRP & -- & 1.9 min \\
IG--PAD & 50 & 5.6 min \\
IG--MASK & 50 & $\approx$5.6 min$^{\dagger}$ \\
IG--zero & 1,000 & 1.49 h \\
SHAP--logit & -- & 59 min \\
SHAP--prob & -- & 4.15 h \\
\bottomrule
\end{tabular}
\caption{Attribution-loop runtime for the primary classifier, summed over en, es, fr, and it. Steps are the IG integration steps needed to pass the completeness criteria. $^{\dagger}$Estimated from IG--PAD at the same step count; the reported IG--MASK scores use 1,000 steps (1.48 h).}
\label{tab:runtime}
\end{table}

The primary IG run recorded Python 3.10.19, PyTorch 2.10.0+cu128, Transformers 5.2.0, spaCy 3.8.11, NumPy 2.2.6, and an NVIDIA L40S GPU. The SHAP runs recorded Python 3.10.19, SHAP 0.49.1, PyTorch 2.10.0+cu128, Transformers 4.43.4, spaCy 3.8.11, NumPy 1.26.4, and an NVIDIA L40S GPU.

\section{Prevalence Reference and Bootstrap Details}
\label{app:bootstrap}

Average Precision is computed with \texttt{sklearn.metrics.average\_precision\_score} over all evaluable source tokens within each language. The horizontal reference in the PR curves is the observed edit prevalence, which is also the expected AP of a random token ranking. Confidence intervals are estimated with 1,000 percentile bootstrap resamples at the sentence-pair level using seed 42. Each bootstrap sample resamples sentence pairs with replacement and then recomputes token-level AP on the resulting pooled tokens.

Macro averages are unweighted averages over languages and are used only as descriptive summaries. The main language-level comparisons are computed on the common token universe of all methods, obtained by joining token attributions by sentence identifier, source-token index, and source-token text. For paired differences, every method is scored on the same 1,000 resamples and the interval is taken over the per-resample AP differences. Table~\ref{tab:ci-appendix} reports the per-method intervals.

\begin{table*}[h]
\centering
\small
\resizebox{\textwidth}{!}{%
\begin{tabular}{llcccccc}
\toprule
Classifier & Eval. set & IG--PAD & IG--MASK & IG--zero & SHAP--prob & SHAP--logit & AttnLRP \\
\midrule
Primary & en & [.581, .632] & [.629, .679] & [.627, .673] & [.693, .733] & [.688, .731] & [.716, .758] \\
Primary & es & [.544, .585] & [.592, .637] & [.597, .639] & [.655, .693] & [.657, .696] & [.656, .695] \\
Primary & fr & [.575, .584] & [.624, .634] & [.626, .635] & [.659, .669] & [.660, .670] & [.663, .672] \\
Primary & it & [.559, .604] & [.595, .642] & [.616, .659] & [.663, .703] & [.664, .706] & [.667, .709] \\
\midrule
French GMM SBERT & en/es/it & [.561, .607] & [.605, .652] & [.613, .657] & [.670, .710] & [.670, .711] & [.680, .721] \\
English CT/NTM GMM SBERT & es/fr/it & [.591, .621] & [.621, .651] & [.639, .668] & [.655, .682] & [.664, .691] & [.689, .717] \\
English LS GMM SBERT & es/fr/it & [.592, .619] & [.587, .614] & [.592, .620] & [.639, .669] & [.626, .655] & [.570, .598] \\
French LS GMM BERT & en/es/it & [.599, .642] & [.635, .679] & [.609, .651] & [.668, .710] & [.669, .711] & [.674, .716] \\
\bottomrule
\end{tabular}
}
\caption{95\% sentence-pair bootstrap intervals for the AP values in Table~\ref{tab:edit-auprc}.}
\label{tab:ci-appendix}
\end{table*}

\section{High-Similarity Subset}
\label{app:similarity}

Table~\ref{tab:similarity} repeats the primary-classifier evaluation on a high-similarity subset. Each language is filtered in the embedding space used to align it, with a lower bound above its alignment threshold $\tau$ from \citet{hilasaca-sanchez-etal-2026-align}: BGE cosine $\ge 0.80$ for English ($\tau = 0.73$) and LaBSE cosine $\ge 0.70$ for Spanish, French, and Italian ($\tau = 0.67$, $0.62$, $0.64$). The upper bound is the same near-copy cutoff of $0.95$. Intervals are 95\% percentile intervals from 500 bootstrap resamples of documents.

\begin{table*}[t]
\centering
\small
\begin{tabular}{lrrrrrrr}
\toprule
 & Pairs & Prev. & Best IG & SHAP & AttnLRP & SHAP $-$ best IG & AttnLRP $-$ best IG \\
\midrule
\multicolumn{8}{l}{\textit{All pairs}} \\
en & 362 & .640 & .654 & .712 & .737 & [+4.3, +7.4] & [+6.6, +9.9] \\
es & 455 & .599 & .618 & .675 & .676 & [+4.2, +7.2] & [+4.2, +7.2] \\
fr & 8,272 & .613 & .630 & .664 & .667 & [+3.0, +3.7] & [+3.4, +4.0] \\
it & 482 & .616 & .637 & .683 & .690 & [+3.0, +5.9] & [+3.9, +6.6] \\
\midrule
\multicolumn{8}{l}{\textit{High-similarity subset (en: BGE $\ge 0.80$; es/fr/it: LaBSE $\ge 0.70$; all $\le 0.95$)}} \\
en & 147 & .552 & .570 & .643 & .670 & [+4.6, +10.1] & [+6.9, +12.9] \\
es & 317 & .562 & .579 & .643 & .645 & [+4.5, +8.3] & [+4.9, +8.4] \\
fr & 4,165 & .525 & .542 & .581 & .583 & [+3.3, +4.3] & [+3.6, +4.5] \\
it & 288 & .551 & .575 & .626 & .629 & [+3.1, +7.2] & [+3.4, +7.3] \\
\bottomrule
\end{tabular}
\caption{Observed-edit AP for the primary classifier on all pairs and on the high-similarity subset. Best IG is the better of IG--MASK and IG--zero in each row. The last two columns give 95\% document-bootstrap intervals, in AP points, for the difference from the best IG baseline.}
\label{tab:similarity}
\end{table*}

\section{Sentence-Level AP}
\label{app:sentence-ap}

Pooled AP ranks tokens from all sentences together, so it depends on how score scales vary across sentences as well as on the ranking within each sentence. Table~\ref{tab:sentence-ap} therefore reports AP computed within each sentence and averaged over sentences, for the primary classifier on the common token universe. Sentences in which all tokens are edited, or none is, have no informative ranking and are excluded (6, 11, 220, and 19 pairs in en, es, fr, and it). \emph{Random} is the expected AP of a random ranking, estimated with 200 permutations per sentence. Intervals are 95\% percentile intervals from 1,000 bootstrap resamples of documents.

\begin{table*}[t]
\centering
\small
\resizebox{\textwidth}{!}{%
\begin{tabular}{lrrrrrrrrrr}
\toprule
 & Pairs & Random & IG--PAD & IG--MASK & IG--zero & SHAP--prob & SHAP--logit & AttnLRP & SHAP $-$ best IG & AttnLRP $-$ best IG \\
\midrule
en & 356 & .669 & .639 & .707 & .682 & .728 & .723 & \textbf{.745} & +2.0 [+0.5, +3.6] & +3.8 [+2.4, +5.3] \\
es & 444 & .638 & .605 & .664 & .659 & \textbf{.707} & .702 & .704 & +4.3 [+2.8, +5.8] & +4.0 [+2.5, +5.5] \\
fr & 8,052 & .645 & .614 & .666 & .663 & .699 & .697 & \textbf{.702} & +3.4 [+3.1, +3.7] & +3.7 [+3.4, +4.0] \\
it & 463 & .651 & .613 & .654 & .669 & \textbf{.720} & .713 & \textbf{.720} & +5.0 [+3.6, +6.5] & +5.0 [+3.6, +6.4] \\
\bottomrule
\end{tabular}
}
\caption{Mean sentence-level AP for the primary classifier. The best value per row is in bold. Best IG is the better of IG--MASK and IG--zero in each language. The last two columns give the difference in AP points with a 95\% document-bootstrap interval. The ordering matches the pooled results in Table~\ref{tab:edit-auprc}.}
\label{tab:sentence-ap}
\end{table*}

\section{Attribution Diagnostics}
\label{app:diagnostics}

For the primary classifier, the numerical IG diagnostics pass the pre-specified completeness criteria in every language. The requested IG setting was 50 integration steps; the implementation was configured to rerun a language with 100 steps if either completeness threshold failed, but this rerun was not triggered in the primary analysis, so all languages retained the 50-step setting. Median relative residuals range from .015\% to .022\%, and 95th-percentile residuals range from .227\% to .508\%, all well below the 1\% and 5\% thresholds, respectively. No pair is excluded because of truncation. IG has 13 coverage exclusions (0.136\% of the 9,584 candidate one-to-one pairs), arising from non-standard source strings for which an evaluable spaCy token could not be matched to a model subword; SHAP has no coverage exclusions under the corresponding segment-to-token mapping, and AttnLRP's 13 exclusions fall within the same pairs. The IG--MASK and IG--zero variants also pass the completeness criteria with 1,000 integration steps. SHAP--logit reproduces the SHAP--prob text segments for every token, and its scores satisfy the Shapley efficiency property (base value plus summed scores equals the logit) in spot checks. AttnLRP relevance does not conserve the logit in our implementation (median relative residual 1.03--1.14), so we use its scores only as a ranking. All comparisons use the common token universe, so the curves in Figure~\ref{fig:pr-curves} and the results in Table~\ref{tab:edit-auprc} (Part A) are directly comparable.

\begin{figure}[h]
\centering
\includegraphics[width=0.95\columnwidth]{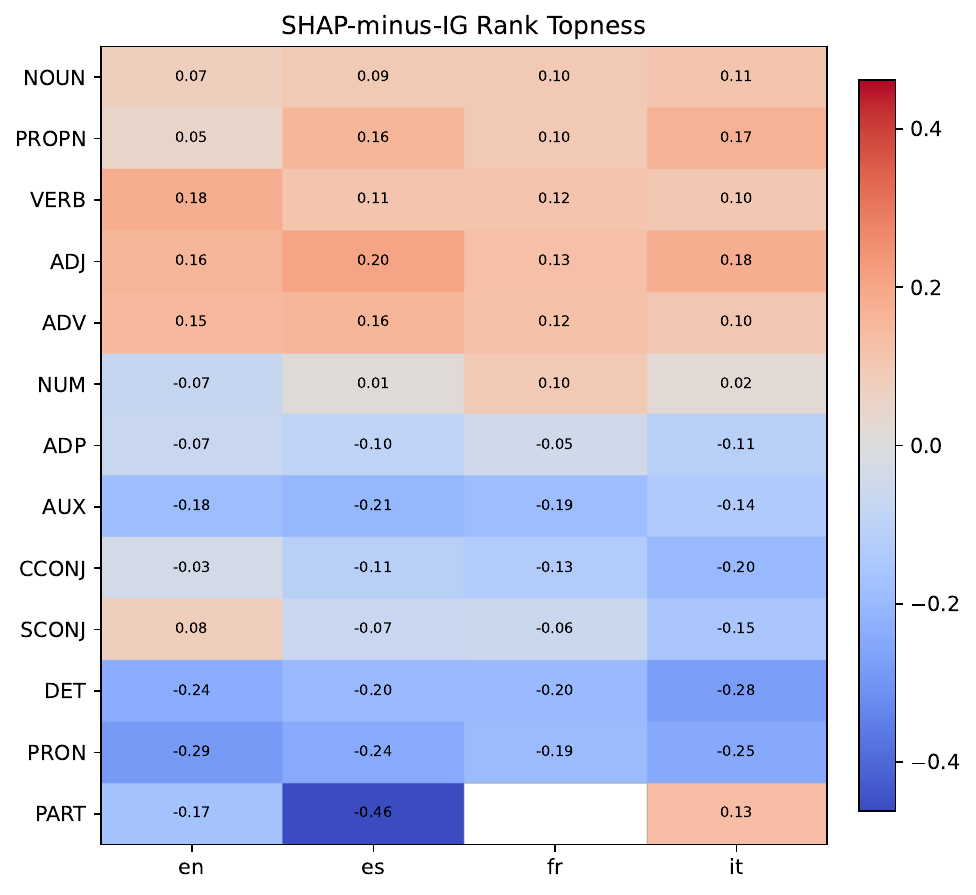}
\caption{POS-level rank disagreement between the primary configurations, SHAP--prob and IG--PAD. Positive values indicate that SHAP ranks the category relatively higher than IG on average, and vice versa. Sparse or opaque POS categories are omitted.}
\label{fig:pos-disagreement}
\end{figure}

Figure~\ref{fig:pos-disagreement} gives a POS-level view of this method divergence. For each language and POS tag, we compute the mean difference between SHAP rank topness and IG rank topness, where topness rescales the language-level ranking so that 1 denotes a token near the top and 0 a token near the bottom. Positive values indicate POS categories ranked higher by SHAP on average, and negative values indicate categories ranked higher by IG.

The pattern is systematic: SHAP assigns higher relative ranks to lexical categories across all four languages, including \textsc{noun}, \textsc{propn}, \textsc{verb}, \textsc{adj}, and \textsc{adv}. Conversely, IG assigns relatively higher ranks to several functional or closed-class categories, especially \textsc{det}, \textsc{pron}, \textsc{aux}, and \textsc{cconj}. For these primary configurations, IG is sensitive to the structural scaffolding of the sentence, whereas SHAP better tracks the lexical content categories where many observed simplification edits occur. Since IG--MASK and IG--zero do not show the negative lexical lifts of IG--PAD (Figure~\ref{fig:pos-ap-lift}), this scaffolding preference is largely a property of the PAD baseline rather than of IG as such. The pattern should still be read as diagnostic rather than causal evidence.

\end{document}